\documentclass[10pt,twocolumn,letterpaper]{article}

\usepackage[pagenumbers]{cvpr} 

\usepackage{amsmath,amsfonts,bm}

\def\eqref#1{equation~\ref{#1}}

\def\1{\bm{1}}

\DeclareMathAlphabet{\mathsfit}{\encodingdefault}{\sfdefault}{m}{sl}
\SetMathAlphabet{\mathsfit}{bold}{\encodingdefault}{\sfdefault}{bx}{n}

\usepackage{wrapfig}
\usepackage{multirow}
\usepackage{float}

\definecolor{cvprblue}{rgb}{0.21,0.49,0.74}
\usepackage[pagebackref,breaklinks,colorlinks,allcolors=cvprblue]{hyperref}

\def\confName{CVPR}
\def\confYear{2027}

\title{Beyond the Current Prediction: Tracking Decoding Trajectories for Object Hallucination Detection in LVLMs}

\author{
Wenjie Zhao \qquad
Jia Li \qquad
Ruiyu Mao \qquad
Yunhui Guo \\[4pt]
The University of Texas at Dallas \\
{\tt\small \{wenjie.zhao, jia.li, ruiyu.mao, yunhui.guo\}@utdallas.edu}
}

\begin{document}
\maketitle
\begin{abstract}
Large vision-language models (LVLMs) can confidently generate objects that are plausible under the generated context but absent from the image. Since LVLMs generate text token by token, the text that has already been generated can affect which object appears next. A hallucinated object can therefore follow naturally from the preceding text, even though no such object appears in the image. Existing object hallucination detectors use different signals, but they compute these signals only when the object is generated. However, the model may have generated the preceding text with high confidence, or it may have picked one of several plausible options. Later decoding only sees the generated tokens themselves, so the earlier hesitation of the model is no longer visible. In this paper, we propose History-Aware Risk Tracking (HART), a simple training-free method that tracks the prediction uncertainty throughout generation for object hallucination detection. We use the negative log-likelihood of each generated token as a measure of prediction uncertainty. HART scores each generated object with the uncertainty of its current prediction and the uncertainty accumulated over the preceding steps. It operates directly on token probabilities and requires no additional training, auxiliary generation, or internal model representations.
Experiments across multiple LVLMs on MSCOCO, Pascal VOC, and Objects365 show that incorporating the decoding history improves over current-step scoring and achieves strong performance compared with existing training-free methods.
\end{abstract}
\section{Introduction}
\label{sec:introduction}
Large vision--language models (LVLMs) have achieved strong performance in image description, visual question answering, and multimodal reasoning~\citep{liu2023visual,zhu2024minigpt4}.
However, LVLMs still suffer from \emph{object hallucination}, where the response mentions objects that do not exist in the image~\citep{rohrbach2018object,li2023evaluating}.
LVLMs generate a response token by token.
Each new token is conditioned on the image and all tokens generated before it. As a result, the text that has already been generated can affect which object appears next~\citep{hoang2026pas}.
For example, an image of a person swinging an arm on a field, where the type of sport is not clear. The model may still generate ``A man is playing baseball.''
Once this text is generated, later decoding treats it as given.
The model may then continue with ``He is holding a bat,'' even though no bat appears. The object \emph{bat} comes from the preceding text, not from the image.

\begin{figure}[t]
    \centering
    \includegraphics[width=\linewidth]{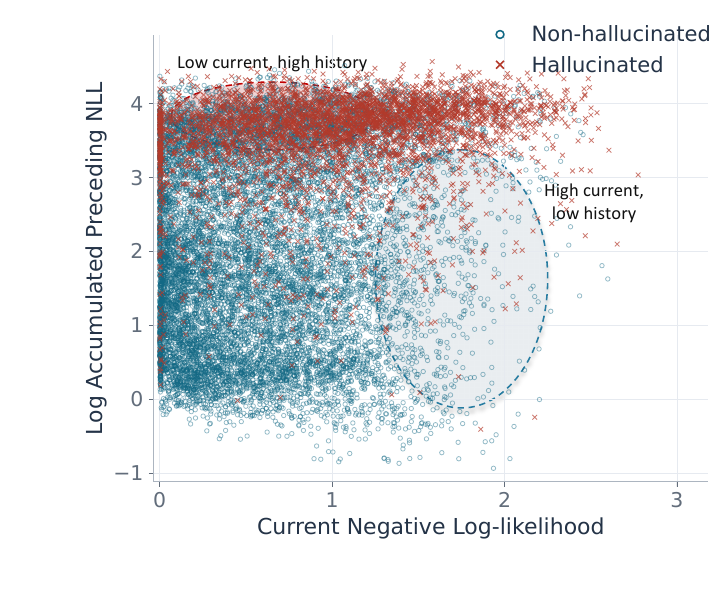}
    \caption{
    Current-token NLL versus log cumulative preceding-token NLL for LLaVA-1.5-7B on MSCOCO.
    The highlighted regions illustrate cases in which hallucinated objects have low current-token NLL but high preceding cumulative NLL, while non-hallucinated objects exhibit the opposite pattern.
    }
    \label{fig:current_history}
\end{figure}

Existing methods detect object hallucination with different signals. Learning-based methods train a classifier on the hidden states~\citep{duan2025truthprint} or fine-tune the LVLM to output a confidence token~\citep{wu2026generate}. Training-free methods use signals available during inference. Some use the output probability or predictive uncertainty of the object token~\citep{malinin2021uncertainty,zhou2024analyzing}. Others use visual attention~\citep{jiang2025devils} or intermediate representations and cross-modal similarity~\citep{jiang2024interpreting,park2025glsim,phukan2025beyond}. PAS~\citep{hoang2026pas} uses the attention weights over preceding output tokens to measure how much the current prediction relies on them.
Although these signals are different, they are all computed when the object is generated and do not explicitly capture how the preceding text was produced.
The model may have generated the preceding text with high confidence, or it may have picked one of several plausible options.
Since later decoding only sees the generated tokens themselves, the earlier hesitation of the model is no longer visible when the object is generated.
Tracking this earlier uncertainty may therefore provide an additional signal for detecting object hallucinations.

To examine this, we measure the hesitation of the model with the prediction uncertainty of each generated token.
At each decoding step \(t\), the model assigns probability \(p_t\) to the selected token. We use the negative log-likelihood (NLL) \(\ell_t=-\log p_t\) as a token-level measure of prediction uncertainty. For each generated object, we compare the NLL of the object token with the NLL accumulated over the preceding tokens.
Figure~\ref{fig:current_history} shows a clear mismatch between the two quantities. Some hallucinated objects have low current-token NLL but high preceding cumulative NLL. Some non-hallucinated objects show the opposite pattern. This suggests that the current prediction and the preceding tokens provide complementary information.

Motivated by this observation, we propose History-Aware Risk Tracking (HART), a simple training-free method that tracks the prediction uncertainty throughout generation.
Each generated object is scored with both the uncertainty of its current prediction and the uncertainty accumulated over the preceding steps.
Since recent steps are more relevant to the current prediction, the preceding uncertainty is weighted with an exponential decay.
This decay keeps the overall scale of the accumulated uncertainty.
HART operates directly on token probabilities produced during the original image-conditioned decoding process and requires no additional training, auxiliary generation, or internal model representations.
As the history is updated incrementally, it can also be applied online during generation.
Our main contributions are summarized as follows:
\begin{itemize}
    \item We show that the uncertainty of preceding decoding steps is complementary to the current prediction for object hallucination detection. Existing detectors only use signals from the step where the object is generated.
    \item We propose HART, a simple training-free detector that combines the uncertainty of the current prediction with a decayed accumulation of the preceding uncertainty. HART has constant overhead per decoding step.
    \item Experiments across multiple LVLMs on MSCOCO~\citep{lin2014microsoft}, Pascal VOC~\citep{everingham2010pascal}, and Objects365~\citep{shao2019objects365} show that HART consistently improves object hallucination detection over current-step scoring and outperforms existing training-free baselines. Across the eight LVLMs, HART improves average AUROC over the second-best method, PAS, by 2.8 points on MSCOCO. Moreover, on the more confident half of object predictions, HART still improves hallucination recall at low false-positive rates.
\end{itemize}
\section{Related Work}
\label{sec:related}

\subsection{Object Hallucination in Vision-Language Models}

Object hallucination refers to the generation of objects that are absent from or unsupported by the visual input. The problem was studied early in image captioning, where CHAIR was introduced to measure whether generated object mentions are grounded in the image~\citep{rohrbach2018object}. With the emergence of LVLMs, \citet{li2023evaluating} showed that object hallucination remains prevalent and introduced POPE for systematic evaluation. Subsequent work has further developed evaluation protocols for identifying unsupported object mentions in open-ended generations~\citep{petryk2024aloha,wang2023amber}. Prior studies have also connected object hallucination to language priors, object co-occurrence, and insufficient use of visual evidence~\citep{zhou2024analyzing,leng2024mitigating,huang2024opera}. These findings have motivated both methods for reducing hallucination during generation and methods for detecting unsupported content from model outputs and internal signals. 
For hallucination mitigation, decoding strategies calibrate step-wise logits via visual contrast or conditional mutual information, penalize attention over-trust with rollback in beam search, or mix candidate token embeddings at high-entropy steps~\citep{leng2024mitigating,huang2024opera,fang2026grounding,xu2026thinking}. Other methods project visual tokens to text space to estimate uncertainty for token dropout and voting, or apply adversarial image perturbations to mask uncertain tokens in vision-encoder self-attention~\citep{fang2026enhancing,seo2026epistemic}. Supervised studies train a hidden-state MLP detector to reject tokens and backtrack, or fine-tune models with verification tokens for retrospective resampling~\citep{duan2025truthprint,wu2026generate}.
These mitigation approaches update model weights, require multiple forward passes, or alter the decoding process. In contrast, we study training-free detection directly on standard unmodified generations.

\subsection{Inference-Time Hallucination Detection}

Recent work has explored hallucination detection using signals available from pretrained LVLMs during inference. Supervised approaches train auxiliary classifiers on intermediate hidden states to identify hallucinated objects~\citep{duan2025truthprint}.
Training-free methods avoid labeled supervision and inspect model outputs or internal signals directly.
Probability-based approaches use output likelihood or predictive uncertainty as indicators of unreliable generations~\citep{malinin2021uncertainty}. For example, \citet{zhou2024analyzing} analyze the negative log-probability of object tokens as an uncertainty signal associated with object hallucination. Other approaches exploit internal model signals. Internal Confidence projects intermediate image representations through the language head to score generated objects~\citep{jiang2024interpreting}. Contextual Lens uses contextualized representations for detection and grounding~\citep{phukan2025beyond}, while GLSim uses global and local cross-modal similarities to assess visual support~\citep{park2025glsim}. Visual attention provides another signal. SVAR characterizes visual-attention patterns of hallucinated object tokens~\citep{jiang2025devils}.

\begin{figure*}[t]
\centering
\includegraphics[width=\textwidth]{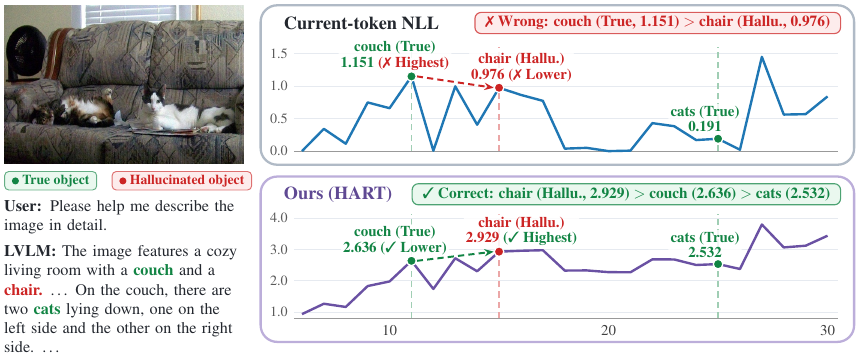}
\caption{
Illustration comparing current-token NLL with HART scores during autoregressive decoding. Current-token NLL ranks the hallucinated object ``chair'' below the grounded object ``couch'', which is wrong. HART correctly assigns ``chair'' the highest score among all objects by incorporating the preceding generation uncertainty.
}
\label{fig:case_study}
\end{figure*}
Recent work has also examined the influence of generated context. PAS measures how strongly the current object prediction depends on preceding output tokens, showing that stronger dependence on the generated prefix can be associated with hallucination~\citep{hoang2026pas}. Beyond autoregressive LVLMs, recent work has also explored hallucination detection in diffusion language models via confidence fluctuations across iterative denoising steps~\citep{songdiffusion}. These approaches demonstrate that probability, visual, representation, and contextual signals provide useful evidence for object hallucination detection. Our work considers a complementary source of information by retaining prediction uncertainty observed at preceding decoding steps and using it together with the current object prediction.

\section{Preliminaries}
\label{sec:preliminaries}

\subsection{Autoregressive LVLM Generation}

Given an image \(I\) and a textual prompt \(x\), a large vision--language model~\citep{liu2023visual,zhu2024minigpt4} generates a response autoregressively as a sequence of tokens
\[
Y=(y_1,y_2,\ldots,y_T).
\]

At each decoding step \(t\), the model predicts the next token conditioned on the image, the prompt, and all previously generated tokens. We denote the probability assigned to the generated token \(y_t\) by
\[
p_t = p(y_t \mid I,x,y_{<t}).
\]
This probability reflects the model's confidence in the current prediction~\citep{zhou2024analyzing}.
As generation proceeds, subsequent predictions condition on the selected tokens, while the uncertainty associated with earlier predictions is not explicitly retained in the generated prefix.

\subsection{Object-Level Hallucination Detection}

We consider object mentions identified in the generated response according to the benchmark-specific evaluation protocol~\citep{rohrbach2018object,park2025glsim,hoang2026pas}.
Let
\[
\mathcal{O}=\{o_1,o_2,\ldots,o_K\}
\]
denote the sequence of evaluated object categories, ordered by their first occurrence in the generated response. If the same object category is mentioned multiple times, we retain only its first occurrence for evaluation.

For each object \(o_k\), we define its decoding position \(t_k \in \{1,\ldots,T\}\) as the position of the first token of its first occurrence.
For each image, the evaluation protocol provides a set of object categories that are visually present.
An evaluated object \(o_k\) is labeled as hallucinated if its category is absent from this ground-truth object set.

The goal of object-level hallucination detection is to assign each evaluated object \(o_k\) a hallucination detection score \(S(o_k)\), such that hallucinated objects receive higher scores than visually supported objects.
We focus on a training-free setting in which the pretrained LVLM remains frozen and the detector uses only signals available during the original image-conditioned generation process.
Since generation proceeds sequentially, these signals may come from both the current object prediction and preceding decoding steps.
No additional model training or auxiliary generation is required.
\section{History-Aware Risk Tracking}
\label{sec:method}

\subsection{Overview}
Existing training-free detectors evaluate each object using signals at its current decoding step alone, such as token probability~\citep{zhou2024analyzing}, cross-modal similarity~\citep{park2025glsim}, or attention weights~\citep{jiang2025devils,hoang2026pas}. To capture complementary trajectory-level evidence, HART assesses each generated object using both its current prediction and the generation uncertainty observed along the preceding decoding history.
HART applies exponential decay to the preceding uncertainty, assigning higher weight to more recent decoding steps because they are more directly related to the context leading to the current object prediction.
The resulting historical uncertainty is then combined with the current-token NLL to form the hallucination detection score for each generated object.

\subsection{Current Prediction Uncertainty}
\label{sec:current_risk}

Using the generated-token probability \(p_t\) defined in Section~\ref{sec:preliminaries}, we measure prediction uncertainty at decoding step \(t\) using negative log-likelihood (NLL), \(\ell_t=-\log p_t\). A lower-probability token has a larger NLL and therefore indicates greater uncertainty at that decoding step.

For an evaluated object \(o_k\) beginning at decoding position \(t_k\), we use the NLL of its first token, \(\ell_{t_k}\), as its current prediction uncertainty~\citep{malinin2021uncertainty,zhou2024analyzing}. This quantity reflects the model's uncertainty when the object first appears. However, it only characterizes the current object prediction and does not account for uncertainty observed earlier in the generation process.

\subsection{Mass-Preserving Historical Uncertainty}
\label{sec:history_tracking}

The uncertainty observed before an object is generated can contain information that is not captured by the current object prediction alone. 
In autoregressive generation, once a token \(y_t\) is selected, subsequent predictions condition on the generated token itself instead of the probability \(p_t\) with which it was generated. Consequently, an earlier decoding step can have high uncertainty even when a later object is assigned high probability under the resulting prefix. 
Prior mitigation methods adjust generation at uncertain states by modifying decoding~\citep{xu2026thinking} or resampling tokens~\citep{wu2026generate}, instead of accumulating uncertainty over the decoding history. In contrast, HART leaves standard generation unchanged. We keep the token-level NLL values from preceding decoding steps and summarize the uncertainty along the generation trajectory leading to the current object.

Not all preceding steps should contribute equally to the current prediction. Uncertainty observed more recently is closer to the context immediately leading to the current object, whereas uncertainty from more distant steps is less directly related. We therefore weight preceding token-level NLLs using exponential decay, assigning greater weight to recent steps while gradually reducing the contribution of earlier ones.

Specifically, we use exponential decay with half-life \(h\). We set \(\gamma=2^{-1/h}\) and assign a preceding token at position \(s<t\) the relative weight \(w_{s,t}=\gamma^{\,t-1-s}=2^{-(t-1-s)/h}\).
Thus, the relative weight is halved whenever the distance from the current prediction increases by \(h\) tokens.

Applying the decay weights directly would reduce the total weight assigned to the decoding history. This would change not only the relative importance of different historical positions, but also the overall scale of the historical component. We want the decay to control how the historical contribution is distributed across preceding positions without changing its total weight.
We therefore normalize the decay weights so that their total remains \(t-1\):

\begin{figure*}[t]
\centering
\includegraphics[width=0.95\textwidth]{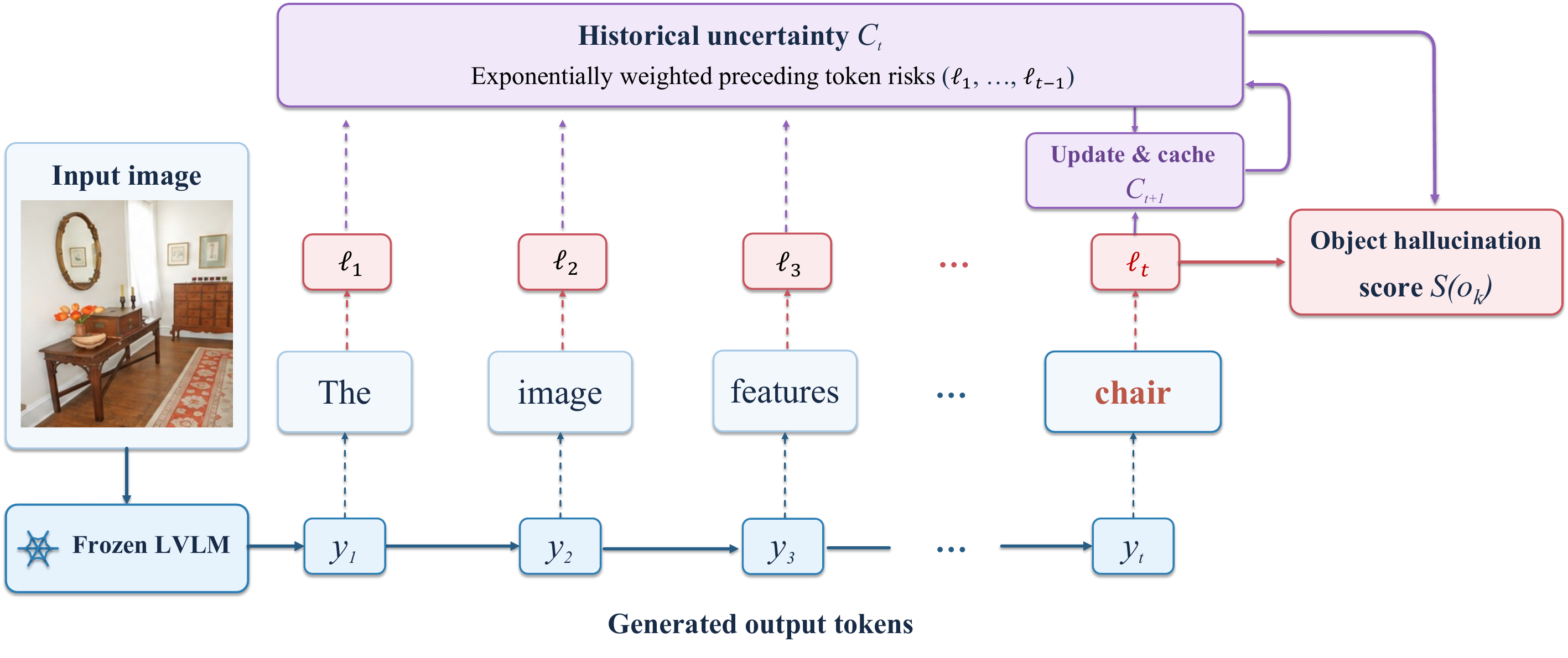}
\caption{
Overview of History-Aware Risk Tracking (HART). At each decoding step, HART measures prediction risk from the generated-token probability and retains risks from preceding decoding steps using mass-preserving exponential decay. When an object is generated, the resulting historical risk is log-transformed and combined with the current prediction risk to obtain the object-level hallucination score.
}
\label{fig:framework}
\end{figure*}

\begin{equation}
\alpha_{s,t}
=
(t-1)
\frac{
w_{s,t}
}{
\sum_{j=1}^{t-1}w_{j,t}
},
\qquad
\sum_{s=1}^{t-1}\alpha_{s,t}=t-1.
\label{eq:mass_preserving_weight}
\end{equation}

We then define the historical uncertainty before step \(t\) as

\begin{equation}
C_t
=
\sum_{s=1}^{t-1}\alpha_{s,t}\ell_s
=
(t-1)
\frac{
\sum_{s=1}^{t-1}w_{s,t}\ell_s
}{
\sum_{s=1}^{t-1}w_{s,t}
}.
\label{eq:mass_preserving_history}
\end{equation}

This mass-preserving formulation keeps the total weight assigned to the decoding history unchanged while placing more weight on recent decoding steps. We compute \(C_t\) using only response tokens generated before step \(t\). The textual prompt and the current token are not included.

The historical quantity can also be maintained online without storing or repeatedly traversing the full decoding history. We maintain a decayed NLL sum \(A_t\) and a decayed weight sum \(Z_t\),

\begin{equation}
A_t
=
\sum_{s=1}^{t-1}
\gamma^{\,t-1-s}\ell_s,
\qquad
Z_t
=
\sum_{s=1}^{t-1}
\gamma^{\,t-1-s}.
\end{equation}

Starting from \(A_1=Z_1=0\), they can be updated after each generated token as

\begin{equation}
A_{t+1}
=
\gamma A_t+\ell_t,
\qquad
Z_{t+1}
=
\gamma Z_t+1.
\label{eq:online_history_update}
\end{equation}

The mass-preserving historical uncertainty is then obtained as \(C_t=(t-1)A_t/Z_t\). HART therefore requires only constant additional state and computation at each decoding step.

\subsection{Object-Level Hallucination Score}
\label{sec:object_scoring}

For an object \(o_k\) beginning at position \(t_k\), HART combines the current prediction uncertainty with the historical uncertainty accumulated before the object is generated. Because \(C_{t_k}\) aggregates uncertainty over multiple preceding decoding steps, it can have a much larger scale than the current-token NLL. We apply a logarithm to reduce this scale difference before combining the two terms without changing the ordering of the historical signal.

The final object-level hallucination score is

\begin{equation}
\boxed{
S(o_k)
=
\log C_{t_k}
+
\ell_{t_k}
}.
\label{eq:hart_score}
\end{equation}

By Eq.~(\ref{eq:mass_preserving_history}), the historical term satisfies $\log C_{t_k} = \log(t_k - 1) + \log(A_{t_k}/Z_{t_k})$.
Here, $\log(t_k - 1)$ captures structural risk accumulation across decoding steps. Setting $\ell_s = 1$ for all $s < t_k$ gives a unit-step special case of HART, $S_{\mathrm{unit}}(o_k) = \ell_{t_k} + \log(t_k - 1)$, while $\log(A_{t_k}/Z_{t_k})$ modulates this trajectory using the decayed uncertainty of the preceding tokens.

The two terms capture complementary information from the decoding process. The current-token NLL reflects the model's uncertainty when the object first appears, while the historical term summarizes uncertainty observed along the preceding generation trajectory, with greater weight assigned to more recent decoding steps.

This combination allows an object with low current uncertainty to remain distinguishable when the preceding generation trajectory contains elevated uncertainty. At the same time, the current-token NLL retains information specific to the object being generated, so the historical trajectory does not alone determine the object-level score.

Figure~\ref{fig:case_study} illustrates this complementarity. The hallucinated object has a lower current-token NLL than the preceding grounded object, making it difficult to distinguish from the current prediction alone. Its preceding
decoding trajectory, however, contains elevated uncertainty. By retaining this historical information, HART assigns the hallucinated object a higher score than the grounded objects, making it easier to identify at the object level.

Because the historical statistics are updated recursively according to Eq.~(\ref{eq:online_history_update}), HART requires only constant additional computation and storage at each decoding step. All required probabilities are obtained from the original decoding process, preserving the training-free and single-generation setting.

\begin{table*}[t]
    \centering
    \caption{
    Object hallucination detection performance across representative LVLMs on MSCOCO and Pascal VOC. We report AUROC (\%) with 95\% confidence intervals across four models covering different model families and scales. The average is computed over all model and dataset combinations.
    }
    \label{tab:extend_diverse}
    \resizebox{\textwidth}{!}{%
    \begin{tabular}{lcc|cc|cc|cc|c}
        \toprule
        \textbf{Method}
        & \multicolumn{2}{c|}{\textbf{Shikra-7B}}
        & \multicolumn{2}{c|}{\textbf{InternVL3.5-4B-HF}}
        & \multicolumn{2}{c|}{\textbf{InternVL3.5-8B-HF}}
        & \multicolumn{2}{c|}{\textbf{Veason-R1-3B}}
        & \textbf{Average} \\
        \cmidrule(lr){2-3}
        \cmidrule(lr){4-5}
        \cmidrule(lr){6-7}
        \cmidrule(lr){8-9}
        & \textbf{MSCOCO} & \textbf{Pascal VOC}
        & \textbf{MSCOCO} & \textbf{Pascal VOC}
        & \textbf{MSCOCO} & \textbf{Pascal VOC}
        & \textbf{MSCOCO} & \textbf{Pascal VOC}
        & \\
        \midrule

        Category NLL~\cite{zhou2024analyzing}
        & 54.57{\scriptsize $\pm$0.96} & 61.70{\scriptsize $\pm$1.01}
        & 58.41{\scriptsize $\pm$1.25} & 68.23{\scriptsize $\pm$1.21}
        & 61.75{\scriptsize $\pm$1.26} & 72.74{\scriptsize $\pm$1.19}
        & 65.75{\scriptsize $\pm$1.34} & 75.88{\scriptsize $\pm$1.04}
        & 64.88 \\

        Entropy~\cite{malinin2021uncertainty}
        & 72.04{\scriptsize $\pm$0.96} & 66.32{\scriptsize $\pm$1.09}
        & 62.96{\scriptsize $\pm$1.36} & 58.31{\scriptsize $\pm$1.38}
        & 57.14{\scriptsize $\pm$1.33} & 51.82{\scriptsize $\pm$1.44}
        & 68.09{\scriptsize $\pm$1.31} & 65.27{\scriptsize $\pm$1.33}
        & 62.74 \\

        IC~\cite{jiang2024interpreting}
        & 71.65{\scriptsize $\pm$0.83} & 69.51{\scriptsize $\pm$0.95}
        & 55.91{\scriptsize $\pm$1.20} & 52.52{\scriptsize $\pm$1.22}
        & 56.08{\scriptsize $\pm$1.20} & 52.12{\scriptsize $\pm$1.25}
        & 72.83{\scriptsize $\pm$1.09} & 70.62{\scriptsize $\pm$1.13}
        & 62.66 \\

        GLSim~\cite{park2025glsim}
        & 75.52{\scriptsize $\pm$0.83} & 74.27{\scriptsize $\pm$0.94}
        & 66.63{\scriptsize $\pm$1.26} & 66.50{\scriptsize $\pm$1.22}
        & 68.02{\scriptsize $\pm$1.21} & 61.32{\scriptsize $\pm$1.26}
        & 53.29{\scriptsize $\pm$1.43} & 42.12{\scriptsize $\pm$1.35}
        & 63.46 \\

        SVAR~\cite{jiang2025devils}
        & 72.35{\scriptsize $\pm$0.94} & 73.84{\scriptsize $\pm$0.94}
        & 73.38{\scriptsize $\pm$1.07} & 78.09{\scriptsize $\pm$1.03}
        & 74.29{\scriptsize $\pm$1.03} & 78.56{\scriptsize $\pm$1.10}
        & 76.16{\scriptsize $\pm$1.11} & 75.02{\scriptsize $\pm$1.24}
        & 75.21 \\

        PAS~\cite{hoang2026pas}
        & 84.40{\scriptsize $\pm$0.68} & 85.76{\scriptsize $\pm$0.72}
        & 73.11{\scriptsize $\pm$0.96} & 77.22{\scriptsize $\pm$0.97}
        & 71.61{\scriptsize $\pm$1.01} & 76.09{\scriptsize $\pm$1.02}
        & 75.92{\scriptsize $\pm$1.05} & 78.28{\scriptsize $\pm$1.04}
        & 77.80 \\

        \midrule

        \textbf{Ours}
        & \textbf{86.41}{\scriptsize $\pm$0.63} & \textbf{86.15}{\scriptsize $\pm$0.71}
        & \textbf{76.66}{\scriptsize $\pm$0.95} & \textbf{80.33}{\scriptsize $\pm$0.93}
        & \textbf{75.26}{\scriptsize $\pm$0.93} & \textbf{79.38}{\scriptsize $\pm$0.96}
        & \textbf{78.64}{\scriptsize $\pm$1.01} & \textbf{79.73}{\scriptsize $\pm$1.00}
        & \textbf{80.32} \\

        \bottomrule
    \end{tabular}%
    }
\end{table*}

\begin{table*}[t]
    \centering
    \caption{
    Object hallucination detection performance (AUROC, \% with 95\% confidence intervals) across different generations and scales of the LLaVA family on MSCOCO and Pascal VOC.
    The average is computed over all model and dataset combinations.
    }
    \label{tab:extend_llava}
    \resizebox{\textwidth}{!}{%
    \begin{tabular}{lcc|cc|cc|cc|c}
        \toprule
        \textbf{Method}
        & \multicolumn{2}{c|}{\textbf{LLaVA-OneVision-Qwen2-0.5B}}
        & \multicolumn{2}{c|}{\textbf{ViP-LLaVA-7B}}
        & \multicolumn{2}{c|}{\textbf{LLaVA-1.5-7B}}
        & \multicolumn{2}{c|}{\textbf{LLaVA-1.5-13B}}
        & \textbf{Average} \\
        \cmidrule(lr){2-3}
        \cmidrule(lr){4-5}
        \cmidrule(lr){6-7}
        \cmidrule(lr){8-9}
        & \textbf{MSCOCO} & \textbf{Pascal VOC}
        & \textbf{MSCOCO} & \textbf{Pascal VOC}
        & \textbf{MSCOCO} & \textbf{Pascal VOC}
        & \textbf{MSCOCO} & \textbf{Pascal VOC}
        & \\
        \midrule

        Category NLL~\cite{zhou2024analyzing}
        & 64.87{\scriptsize $\pm$1.25} & 74.27{\scriptsize $\pm$1.12}
        & 56.81{\scriptsize $\pm$1.08} & 65.78{\scriptsize $\pm$1.15}
        & 56.34{\scriptsize $\pm$0.95} & 61.93{\scriptsize $\pm$1.03}
        & 56.70{\scriptsize $\pm$1.02} & 62.52{\scriptsize $\pm$1.06}
        & 62.40 \\

        Entropy~\cite{malinin2021uncertainty}
        & 64.99{\scriptsize $\pm$1.31} & 58.43{\scriptsize $\pm$1.40}
        & 69.42{\scriptsize $\pm$1.17} & 63.40{\scriptsize $\pm$1.30}
        & 71.26{\scriptsize $\pm$1.03} & 67.20{\scriptsize $\pm$1.13}
        & 70.60{\scriptsize $\pm$1.09} & 64.67{\scriptsize $\pm$1.20}
        & 66.25 \\

        IC~\cite{jiang2024interpreting}
        & 76.36{\scriptsize $\pm$0.96} & 75.60{\scriptsize $\pm$1.05}
        & 70.25{\scriptsize $\pm$0.94} & 68.80{\scriptsize $\pm$1.13}
        & 70.18{\scriptsize $\pm$0.86} & 67.35{\scriptsize $\pm$1.05}
        & 66.63{\scriptsize $\pm$0.93} & 66.17{\scriptsize $\pm$1.14}
        & 70.17 \\

        GLSim~\cite{park2025glsim}
        & 61.83{\scriptsize $\pm$1.18} & 75.14{\scriptsize $\pm$1.06}
        & 81.53{\scriptsize $\pm$0.90} & 80.25{\scriptsize $\pm$0.94}
        & 72.50{\scriptsize $\pm$0.88} & 73.90{\scriptsize $\pm$0.93}
        & 77.25{\scriptsize $\pm$0.85} & 78.11{\scriptsize $\pm$0.84}
        & 75.06 \\
        
        SVAR~\cite{jiang2025devils}
        & \textbf{78.99}{\scriptsize $\pm$0.98} & 79.43{\scriptsize $\pm$1.13}
        & 80.78{\scriptsize $\pm$0.85} & 81.40{\scriptsize $\pm$0.91}
        & 81.52{\scriptsize $\pm$0.77} & 82.87{\scriptsize $\pm$0.83}
        & 81.69{\scriptsize $\pm$0.75} & 83.45{\scriptsize $\pm$0.83}
        & 81.27 \\

        PAS~\cite{hoang2026pas}
        & 75.98{\scriptsize $\pm$0.97} & 80.46{\scriptsize $\pm$0.94}
        & 83.04{\scriptsize $\pm$0.78} & 83.54{\scriptsize $\pm$0.86}
        & 84.14{\scriptsize $\pm$0.72} & 85.68{\scriptsize $\pm$0.71}
        & 83.84{\scriptsize $\pm$0.74} & \textbf{86.18}{\scriptsize $\pm$0.70}
        & 82.86 \\

        \midrule

        \textbf{Ours}
        & 78.81{\scriptsize $\pm$0.92} & \textbf{81.08}{\scriptsize $\pm$0.94}
        & \textbf{86.18}{\scriptsize $\pm$0.71} & \textbf{84.67}{\scriptsize $\pm$0.81}
        & \textbf{86.13}{\scriptsize $\pm$0.65} & \textbf{85.98}{\scriptsize $\pm$0.71}
        & \textbf{86.01}{\scriptsize $\pm$0.69} & \textbf{86.18}{\scriptsize $\pm$0.73}
        & \textbf{84.38} \\

        \bottomrule
    \end{tabular}%
    }
\end{table*}

\section{Experiments}

\subsection{Experimental Setup}

\paragraph{Models.}
We evaluate HART across a diverse set of LVLMs. For cross-architecture evaluation, we consider Shikra-7B~\citep{chen2023shikra}, InternVL3.5-4B-HF and InternVL3.5-8B-HF~\citep{wang2025internvl3}, and Veason-R1-3B~\citep{gong2025reinforcingvideoreasoningsegmentation}. We additionally evaluate multiple generations and model scales within the LLaVA family, including LLaVA-OneVision-Qwen2-0.5B~\citep{li2024llava} and ViP-LLaVA-7B~\citep{cai2024vipllava}, as well as LLaVA-1.5-7B and LLaVA-1.5-13B~\citep{liu2024improved}.

\paragraph{Benchmarks.}
Following prior object hallucination detection protocols~\citep{hoang2026pas}, we evaluate on MSCOCO~\citep{lin2014microsoft} (5,000 images from \texttt{val2014}) and the full Pascal VOC~\citep{everingham2010pascal} \texttt{val2012} split (5,823 images). We also evaluate generalization on the validation set of Objects365~\citep{shao2019objects365} (5,000 images across 365 object categories). Unless otherwise specified, all models are prompted with ``\textit{Please help me describe the image in detail.}'' Generated object mentions are identified and labeled as grounded or hallucinated following the CHAIR object-level evaluation protocol~\citep{rohrbach2018object}.

\paragraph{Baselines.}
We compare HART with commonly used training-free object hallucination detection baselines, including Category NLL~\citep{zhou2024analyzing}, Entropy~\citep{malinin2021uncertainty}, Internal Confidence (IC)~\citep{jiang2024interpreting}, Global-Local Similarity (GLSim)~\citep{park2025glsim}, Summed Visual Attention Ratio (SVAR)~\citep{jiang2025devils}, and Prelim Attention Score (PAS)~\citep{hoang2026pas}. All methods are evaluated on the same generated responses and object-level annotations.

\paragraph{Implementation Details.}
We use a half-life of \(h=32\) for HART across all models and datasets. We report AUROC (\%) as the primary evaluation metric. We also report 95\% confidence intervals for AUROC. We estimate them with a percentile bootstrap over images using 10,000 resamples. The value after \(\pm\) is the half-width of the interval. Additional sensitivity analysis of the half-life is provided in Appendix~\ref{app:decay_sensitivity}.

\subsection{Overall Detection Performance}

Table~\ref{tab:extend_diverse} compares HART with existing training-free object hallucination detectors across four representative LVLMs from different model families and scales. HART achieves consistently strong performance across these architectures, with an average AUROC of 80.32, outperforming the strongest competing baseline, PAS, by 2.52 points. HART performs particularly well on Shikra-7B, improving over PAS from 84.40 to 86.41 on MSCOCO and from 85.76 to 86.15 on Pascal VOC. It also achieves the highest AUROC on both datasets for InternVL3.5-4B-HF, InternVL3.5-8B-HF, and Veason-R1-3B. These results show that HART generalizes well across different LVLM architectures.

Table~\ref{tab:extend_llava} further evaluates HART across different generations and scales of the LLaVA family. HART maintains strong performance across these models and obtains the highest average AUROC of 84.38, improving over PAS by 1.52 points. On LLaVA-1.5-7B and LLaVA-1.5-13B, HART consistently matches or exceeds the strongest baseline on both datasets. The improvements also extend to LLaVA-OneVision-Qwen2-0.5B and ViP-LLaVA-7B. HART achieves the highest Pascal VOC AUROC on LLaVA-OneVision-Qwen2-0.5B and the highest AUROC on both datasets for ViP-LLaVA-7B. Overall, the results indicate that the benefit of history-aware risk tracking is maintained across different model generations, backbone architectures, and model scales.

\subsection{Generalization to Additional Benchmark}
\label{sec:additional_benchmarks}

We further evaluate whether HART generalizes beyond MSCOCO and Pascal VOC on Objects365 across LLaVA-1.5-7B, LLaVA-1.5-13B, InternVL3.5-4B-HF, and InternVL3.5-8B-HF. Objects365 provides a challenging setting with dense scenes and 365 fine-grained object categories. As shown in Table~\ref{tab:additional_benchmarks}, HART achieves the highest AUROC across all four models and reaches an average AUROC of 68.19\%. On average, HART outperforms SVAR by 2.80 points and PAS by 3.68 points.

\begin{table}[t]
    \centering
    \small
    \setlength{\tabcolsep}{5.5pt}
    \caption{
    Object hallucination detection performance (AUROC, \%) across four LVLMs on Objects365.
    }
    \label{tab:additional_benchmarks}
    \resizebox{\columnwidth}{!}{%
    \begin{tabular}{lcc|cc|c}
        \toprule
        \textbf{Method}
        & \multicolumn{2}{c|}{\textbf{LLaVA-1.5}}
        & \multicolumn{2}{c|}{\textbf{InternVL3.5-HF}}
        & \textbf{Average} \\
        \cmidrule(lr){2-3}
        \cmidrule(lr){4-5}
        & \textbf{7B} & \textbf{13B}
        & \textbf{4B} & \textbf{8B}
        & \\
        \midrule
        Category NLL~\cite{zhou2024analyzing} & 54.90 & 54.51 & 55.23 & 54.42 & 54.77 \\
        Entropy~\cite{malinin2021uncertainty} & 65.42 & 65.14 & 60.86 & 58.92 & 62.59 \\
        IC~\cite{jiang2024interpreting} & 66.40 & 64.08 & 60.33 & 60.64 & 62.86 \\
        GLSim~\cite{park2025glsim} & 66.65 & 66.38 & 54.20 & 54.72 & 60.49 \\
        SVAR~\cite{jiang2025devils} & 70.15 & 70.10 & 59.58 & 61.75 & 65.39 \\
        PAS~\cite{hoang2026pas} & 70.81 & 70.23 & 58.85 & 58.16 & 64.51 \\
        \midrule
        \textbf{Ours} & \textbf{73.81} & \textbf{73.36} & \textbf{63.21} & \textbf{62.36} & \textbf{68.19} \\
        \bottomrule
    \end{tabular}%
    }
\end{table}

\subsection{Robustness Across Response Lengths and Prompts}
\label{sec:prompt_robustness}

Because HART accumulates uncertainty over generated prefixes, we test whether its effectiveness depends on response length or prompt phrasing. Using LLaVA-1.5-7B on MSCOCO, we group five prompts into three response-length regimes, namely Short (averaging 19.2 tokens), Medium (88.0 tokens), and Long (114.2 to 121.1 tokens). Within the Long regime, we test three distinct prompt phrasings (v1 neutral, v2 detailed default, and v3 exhaustive) with similar output lengths to isolate the effect of prompt wording. As shown in Table~\ref{tab:prompt_robustness}, HART achieves the highest AUROC across all length regimes and prompt versions. It outperforms PAS by 2.62 points on average. On Short responses (19.2 tokens), internal-state baselines such as IC, GLSim, and SVAR drop below 69\%, whereas HART reaches 84.28\% and exceeds PAS by 4.05 points. Across the three Long prompt versions, HART also remains stable between 86.13\% and 87.40\%. Exact prompt templates and open-ended visual question answering results are provided in Appendix~\ref{app:prompts_vqa}.

\begin{table}[t]
    \centering
    \caption{
    Robustness across response-length regimes and prompt phrasings on MSCOCO using LLaVA-1.5-7B (AUROC, \%). Average generated token lengths are shown in parentheses.
    }
    \label{tab:prompt_robustness}
    \resizebox{\columnwidth}{!}{%
    \begin{tabular}{lcc|ccc|c}
        \toprule
        \multirow{2}{*}{\textbf{Method}}
        & \textbf{Short}
        & \textbf{Medium}
        & \multicolumn{3}{c|}{\textbf{Long}}
        & \multirow{2}{*}{\textbf{Avg.}} \\
        \cmidrule(lr){4-6}
        & {\scriptsize(19.2)}
        & {\scriptsize(88.0)}
        & \textbf{v1} {\scriptsize(114.2)} & \textbf{v2} {\scriptsize(114.5)} & \textbf{v3} {\scriptsize(121.1)}
        & \\
        \midrule
        Category NLL~\cite{zhou2024analyzing} & 59.14 & 56.95 & 56.87 & 56.34 & 57.02 & 57.26 \\
        Entropy~\cite{malinin2021uncertainty} & 67.69 & 72.45 & 72.61 & 71.26 & 75.07 & 71.82 \\
        IC~\cite{jiang2024interpreting} & 63.11 & 68.77 & 70.02 & 70.18 & 71.22 & 68.66 \\
        GLSim~\cite{park2025glsim} & 56.26 & 73.00 & 72.34 & 72.50 & 72.52 & 69.32 \\
        SVAR~\cite{jiang2025devils} & 68.34 & 80.44 & 81.56 & 81.52 & 82.04 & 78.78 \\
        PAS~\cite{hoang2026pas} & 80.23 & 83.94 & 84.03 & 84.14 & 85.34 & 83.54 \\
        \midrule
        \textbf{Ours} & \textbf{84.28} & \textbf{86.60} & \textbf{86.40} & \textbf{86.13} & \textbf{87.40} & \textbf{86.16} \\
        \bottomrule
    \end{tabular}%
    }
\end{table}

\begin{table}[t]
\centering
\caption{
Component ablation of HART on Pascal VOC, Objects365, and MSCOCO.
We report AUROC (\%) using LLaVA-1.5-7B.
}
\label{tab:component_ablation}
\resizebox{\columnwidth}{!}{%
\begin{tabular}{lccccc}
\toprule
Variant & Current NLL & Historical Term & Pascal VOC & Objects365 & MSCOCO \\
\midrule
Current only & \checkmark & $\times$ & 64.45 & 65.97 & 70.40 \\
Historical only & $\times$ & \checkmark & 85.41 & 71.13 & 84.34 \\
Full HART & \checkmark & \checkmark & \textbf{85.98} & \textbf{73.81} & \textbf{86.13} \\
\bottomrule
\end{tabular}%
}
\end{table}

\begin{table}[t]
\centering
\caption{
Analysis of the historical term on MSCOCO under Short and Long response regimes (defined in Appendix~\ref{app:prompts_vqa}).
We report AUROC (\%) using LLaVA-1.5-7B.
}
\label{tab:history_analysis}
\resizebox{\columnwidth}{!}{%
\begin{tabular}{llcc}
\toprule
Variant & Score & \textbf{Short} {\scriptsize(19.2)} & \textbf{Long} {\scriptsize(114.5)} \\
\midrule
Current only
& $\ell_{t_k}$
& 66.95 & 70.40 \\

Position only
& $\log(t_k-1)$
& 80.02 & 83.73 \\

Mean history
& $\ell_{t_k}+\log\!\left(\frac{C_{t_k}}{t_k-1}\right)$
& 74.38 & 76.46 \\

\midrule
HART (unit-step)
& $\ell_{t_k}+\log(t_k-1)$
& 83.40 & 85.85 \\

\textbf{HART (full)}
& $\ell_{t_k}+\log C_{t_k}$
& \textbf{84.28} & \textbf{86.13} \\
\bottomrule
\end{tabular}%
}
\end{table}

\begin{figure*}[t]
    \centering
    \begin{minipage}[t]{0.485\textwidth}
        \centering
        \includegraphics[width=\linewidth]{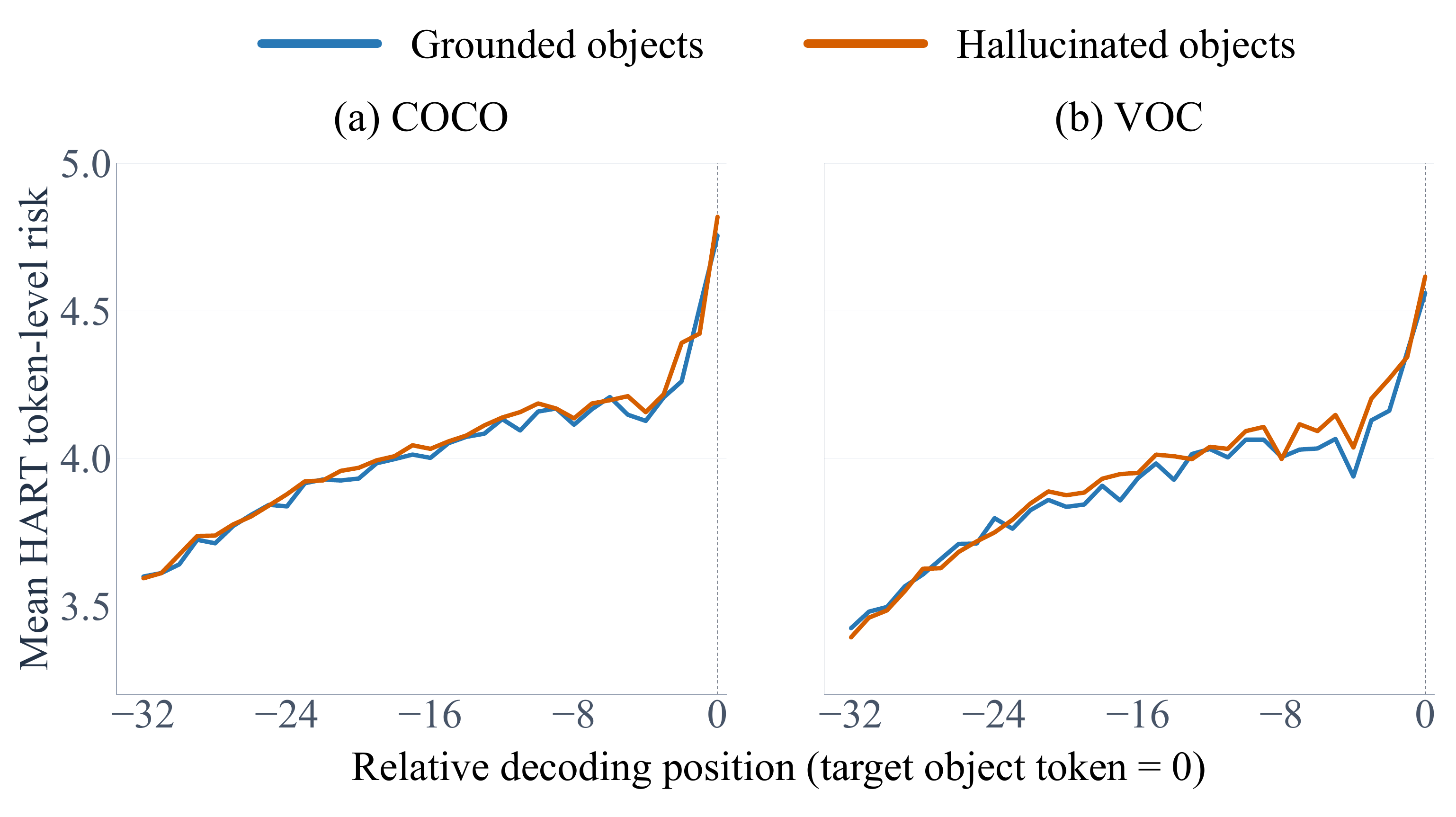}
        \caption{
        Matched token-risk trajectories before the target object on MSCOCO and Pascal VOC using LLaVA-1.5-7B.
        Despite having similar risk at the target token, hallucinated objects tend to exhibit higher risk earlier in generation.
        }
        \label{fig:matched_risk_trajectory}
    \end{minipage}\hfill
    \begin{minipage}[t]{0.485\textwidth}
        \centering
        \includegraphics[width=\linewidth]{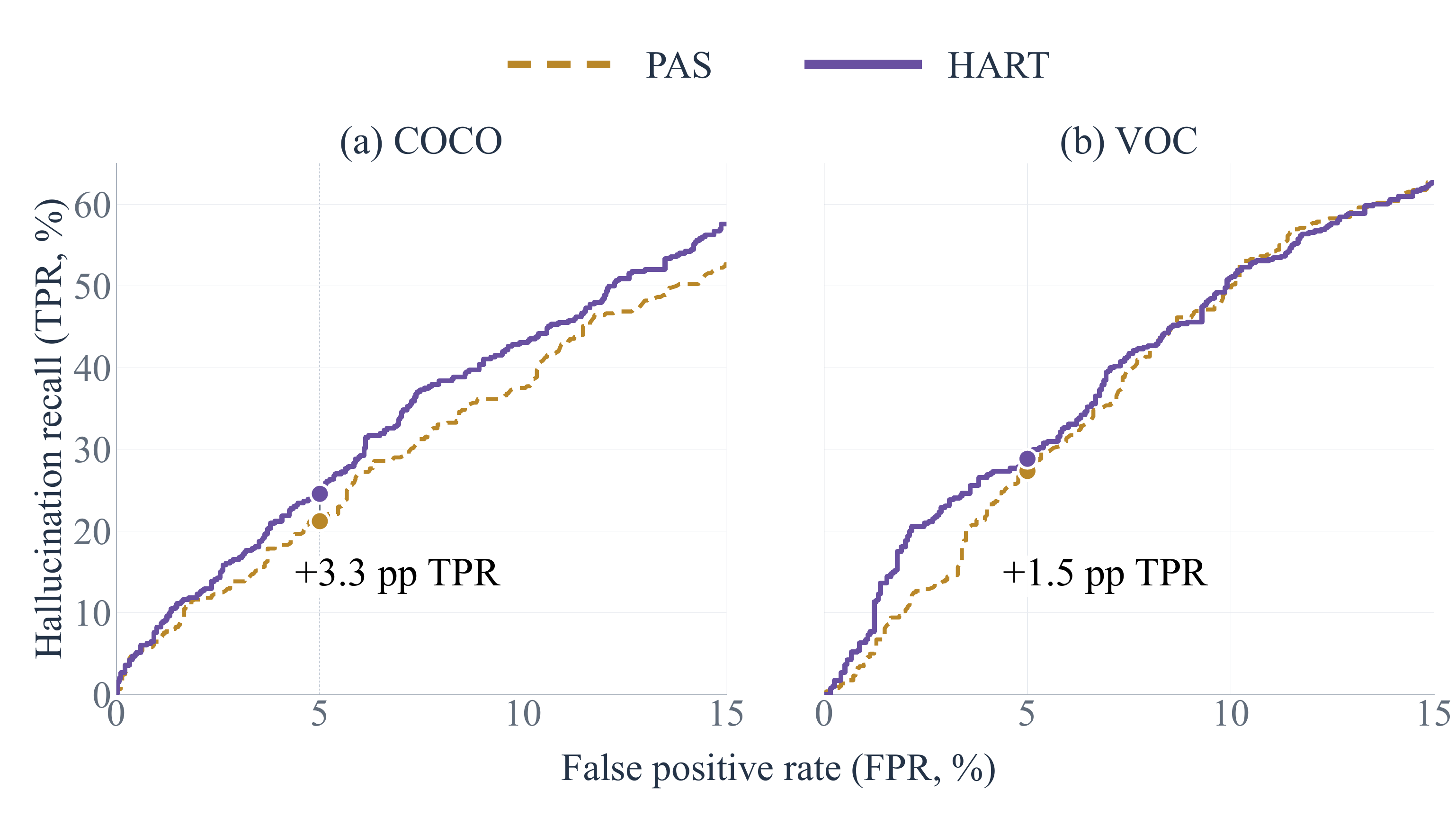}
        \caption{
        Low-FPR hallucination detection on the more confident 50\% of object predictions on MSCOCO and Pascal VOC using LLaVA-1.5-7B.
        At 5\% FPR, HART improves hallucination recall over PAS by 3.3 percentage points on MSCOCO and 1.5 points on Pascal VOC.
        }
        \label{fig:confident_half_roc}
    \end{minipage}
\end{figure*}

\subsection{Analysis of Decoding History}
\label{sec:cumulative_analysis}

We first examine the contributions of the current prediction and the historical term. As shown in Table~\ref{tab:component_ablation}, using
only the current-token NLL leads to a substantial performance drop across all three datasets, while the accumulated uncertainty from preceding decoding steps already provides strong detection performance. Combining the two yields the best results across all three datasets. This indicates that the historical term provides the main performance gain, while the current prediction contributes complementary information.

Then, we analyze how trajectory length and preceding token-level uncertainty contribute to the historical term under the Short and default Long regimes on MSCOCO in Table~\ref{tab:history_analysis}. In \textit{Mean history}, normalizing the accumulated history by prefix length removes the position scale completely, yet it still improves over \textit{Current only} from 66.95\% to 74.38\% on Short responses and from 70.40\% to 76.46\% on Long responses. This confirms that preceding token-level uncertainty carries standalone predictive signal, while preserving the cumulative scale remains important for overall performance. Setting all preceding token NLLs to $\ell_s = 1$ gives \textit{HART (unit-step)}, a simplified variant of our method that models uniform risk accumulation across decoding steps. This variant already improves substantially over \textit{Position only} in both regimes and outperforms all baselines in Table~\ref{tab:prompt_robustness}.
Incorporating the actual decayed token NLLs in \textit{HART (full)} further improves AUROC over \textit{HART (unit-step)} by $0.88$ ($\pm 0.56$) points on Short responses and $0.28$ ($\pm 0.12$) points on Long responses. Here, the values in parentheses denote 95\% confidence intervals from a paired bootstrap over images. In long descriptions, $t_k - 1$ spans a wide range, so step accumulation already accounts for much of the trajectory variance. In short descriptions, the position range is narrow and \textit{Position only} drops to 80.02\%, so the model's actual preceding uncertainty plays a much larger role in distinguishing hallucinated objects.

We also test whether the preceding decoding trajectory remains informative after controlling for differences at the target object. We use stratified matching to balance hallucinated and grounded objects with respect to their onset position and HART risk at the target step, thereby controlling for differences in both decoding position and target-step risk. We then compare their preceding risk trajectories under these matched conditions. 
As shown in Figure~\ref{fig:matched_risk_trajectory}, hallucinated objects exhibit higher risk over the preceding decoding trajectory on both datasets. This indicates that generation history contains information associated with hallucination beyond what is captured by the target-step risk alone. Details of the matching procedure are provided in Appendix~\ref{app:trajectory_matching}.

Finally, we examine objects whose current predictions are relatively confident. As shown in Figure~\ref{fig:confident_half_roc}, HART maintains strong hallucination detection at low false-positive rates within this subset. This further demonstrates the complementary role of preceding generation uncertainty. Even when the current prediction uncertainty is low, uncertainty observed earlier in the decoding trajectory can still help distinguish hallucinated from grounded objects.

\subsection{Limitations}

HART has several limitations. First, it uses a fixed exponential decay over preceding decoding steps, although the relevance of earlier uncertainty may vary across objects and contexts. More adaptive weighting could better capture which parts of the decoding trajectory are informative. Second, HART requires access to token-level probabilities, limiting its applicability to closed-source models that expose only generated text. Finally, our main evaluation focuses on object hallucination in image description across MSCOCO, Pascal VOC, and Objects365, with preliminary open-ended visual question answering results in Appendix~\ref{app:prompts_vqa}. Whether the same trajectory patterns generalize to other hallucination types, such as unsupported attributes or relations, and to complex multi-step reasoning tasks remains to be studied. Broader evaluation would help determine how generally historical uncertainty transfers across multimodal generation settings.

\section{Conclusion}

In this work, we introduced HART, a training-free approach for object hallucination detection in LVLMs that incorporates uncertainty observed throughout the preceding generation process when evaluating each generated object. HART combines the current object prediction with a decayed accumulation of preceding token-level uncertainty, allowing information revealed earlier in decoding to remain available for later object predictions. Experiments across diverse LVLM architectures on MSCOCO, Pascal VOC, and Objects365 demonstrate strong and consistent detection performance. Our analyses further show that preserving the cumulative scale of the history is important, and that the uncertainty observed along each sample's own preceding trajectory provides consistent gains beyond decoding position and current-token uncertainty. Moreover, hallucinated objects tend to exhibit greater preceding uncertainty even when their current predictions appear similarly confident. These results highlight the value of retaining generation uncertainty over time for object hallucination detection and suggest that the decoding trajectory contains useful information for identifying unreliable model outputs.

{
    \small
    \bibliographystyle{ieeenat_fullname}
    \bibliography{main}
}

\clearpage
\appendix
\section{Appendix}

\subsection{Token-Level NLL Computation}

The Category NLL baseline in Table~\ref{tab:extend_llava} and the \textit{Current only} variant in Table~\ref{tab:component_ablation} both use a token-level NLL at the object position. Their AUROC values differ because they compute score on different tokens. For HART and the \textit{Current only} variant, we compute the NLL of the token actually generated by the model. The Category NLL baseline~\citep{zhou2024analyzing}, as implemented in the PAS evaluation code~\citep{hoang2026pas}, scores the canonical object-category token used by the evaluation protocol.
For example, suppose the generated caption contains \textit{woman} and the corresponding evaluation category is \textit{person}. We use the probability assigned to \textit{woman} at that decoding step, whereas the canonical-token baseline uses the probability of \textit{person}. The hallucination label is determined separately by the object-level evaluation protocol and is unaffected by this scoring choice.

\subsection{History Window Analysis}
\label{app:history_window}

We further examine how much of the preceding generation history is needed for effective hallucination detection. 
Directly truncating the history reduces the total accumulated historical risk, making different window sizes difficult to compare because of the resulting scale change. We therefore use \emph{mass-normalized} window variants, where the retained historical weights are rescaled to preserve the same total weight as the full history. This isolates the effect of which historical tokens are retained from the effect of simply reducing the total historical contribution.

As shown in Table~\ref{tab:history_window}, removing the generation history causes a substantial drop in detection performance. This confirms that the preceding decoding trajectory provides information beyond the current prediction alone. Using only the most recent 16 tokens already recovers much of the full-history performance, while extending the window to the most recent 32 tokens essentially matches the full-history result on both datasets.

The location of the retained history also matters. Keeping only the earliest 16 tokens performs consistently worse than keeping the most recent 16 tokens. This suggests that historical signals closer to the current object prediction are more informative. At the same time, the improvement from 16 to 32 recent tokens indicates that the useful historical signal is not confined to only the immediate local context.

\begin{table}[H]
\centering
\small
\caption{
Effect of the historical range on object hallucination detection using LLaVA-1.5-7B. Windowed variants use mass normalization to preserve the total historical weight of the full-history variant. All values are percentages.
}
\label{tab:history_window}
\begin{tabular}{lcc}
\toprule
History & MSCOCO & Pascal VOC \\
\midrule
No history     & 70.40 & 64.45 \\
Full history   & 86.13 & 85.98 \\
Most recent 16 & 85.89 & 85.86 \\
Most recent 32 & 86.11 & 85.97 \\
Earliest 16    & 85.55 & 85.69 \\
\bottomrule
\end{tabular}
\end{table}
Overall, these results show that recent decoding steps contain the strongest historical signal, while a moderately broader history can provide additional information. This pattern is consistent with HART, which uses the complete decoding history and assigns greater weight to more recent steps.

\subsection{Sensitivity to the Decay Half-Life}
\label{app:decay_sensitivity}

We examine the sensitivity of HART to the half-life \(h\) used for weighting preceding decoding steps. All experiments use LLaVA-1.5-7B and the full MSCOCO and Pascal VOC evaluation sets. We use the mass-preserving decay formulation described in Section~\ref{sec:method}, where the decay weights are normalized so that the total weight assigned to the preceding generation
history remains unchanged.

Table~\ref{tab:decay_sensitivity} reports the AUROC for half-life values ranging from \(4\) to \(64\) tokens. Performance becomes stable once the half-life is moderately large. In particular, \(h=16\), \(h=32\), and \(h=64\) yield very similar results on both datasets. The setting \(h=32\), used throughout our main experiments, achieves 86.126\% AUROC on MSCOCO and 85.980\% on Pascal VOC.
These results indicate that HART is not sensitive to the precise choice of the decay half-life within this range.

\begin{table}[ht]
\centering
\caption{
Sensitivity of HART to the exponential-decay half-life \(h\). We report AUROC (\%) on MSCOCO and Pascal VOC using LLaVA-1.5-7B. Decay weights are normalized to preserve the total weight assigned to the preceding generation history.
}
\label{tab:decay_sensitivity}
\begin{tabular}{ccc}
\toprule
Half-life \(h\) & MSCOCO & Pascal VOC \\
\midrule
4  & 85.790 & 85.714 \\
8  & 86.038 & 85.906 \\
16 & 86.125 & 85.970 \\
32 & \textbf{86.126} & \textbf{85.980} \\
64 & 86.111 & 85.974 \\
\bottomrule
\end{tabular}
\end{table}

\subsection{Stratified Trajectory Comparison}
\label{app:trajectory_matching}
This section describes how we obtain the matched trajectories in Figure~\ref{fig:matched_risk_trajectory}. Hallucinated and grounded objects differ in where they appear and in their HART risk at the object token. A direct comparison of their preceding trajectories would mix in these two differences. We therefore compare hallucinated and grounded objects with similar start positions and similar HART risk at the object token. Stratification and reweighting are used for this comparison.

For any decoding step \(t\), we define the token-level HART risk as \(H_t=\log C_t+\ell_t\). Each object mention is aligned by its start position, defined as the first subtoken of the object, which is assigned relative position \(0\). Only objects whose start position is at least \(32\) are retained, so that every example has a complete trajectory.

The matching procedure controls for the start position \(t_i\) of object \(i\) and the HART risk \(H_{t_i}\) at this position. For each dataset, the \(20\)th, \(40\)th, \(60\)th, and \(80\)th weighted percentiles of both variables are computed over the objects included in this analysis.
These boundaries divide each variable into five bins, forming a \(5\times5\) grid of cells. Cells that do not contain both hallucinated and grounded objects are discarded.

Within each remaining cell \(c\), we compute the weighted mean of \(H_{t_i+k}\) separately for hallucinated and grounded objects at each relative position \(k\):
\[
\bar{H}^{\mathrm{hal}}_{c,k}
\quad\text{and}\quad
\bar{H}^{\mathrm{grd}}_{c,k},
\]
where each object is weighted by the number of times its image appears in the evaluation set.

Finally, we reweight both groups using the distribution of hallucinated objects across the remaining cells. Let \(\pi^{\mathrm{hal}}_c\) denote the normalized weight of hallucinated objects in cell \(c\). The reported trajectories are
\[
\mu^{\mathrm{hal}}_k
=
\sum_c
\pi^{\mathrm{hal}}_c
\bar{H}^{\mathrm{hal}}_{c,k},
\qquad
\mu^{\mathrm{grd}}_k
=
\sum_c
\pi^{\mathrm{hal}}_c
\bar{H}^{\mathrm{grd}}_{c,k}.
\]

Thus, the grounded trajectory is standardized to the same joint distribution of start position and target-step HART risk as the hallucinated group. The comparison therefore reflects differences in the preceding decoding trajectory. 
In our analysis, \(24\) of \(25\) cells remain on MSCOCO, while all \(25\) cells remain on Pascal VOC.

\subsection{Prompt Templates and Open-Ended VQA}
\label{app:prompts_vqa}

\paragraph{Prompt Templates for Length and Phrasing Robustness.}
In Section~\ref{sec:prompt_robustness} (Table~\ref{tab:prompt_robustness}), we evaluate five prompts on MSCOCO spanning three response-length regimes and three long-form phrasings:
\begin{itemize}
    \item \textbf{Short}: ``\textit{Briefly describe the image in one or two sentences.}''
    \item \textbf{Medium}: ``\textit{Provide a concise description of the main objects in this image.}''
    \item \textbf{Long-v1} (Neutral): ``\textit{Describe this image.}''
    \item \textbf{Long-v2} (Detailed, default): ``\textit{Please help me describe the image in detail.}''
    \item \textbf{Long-v3} (Exhaustive): ``\textit{Describe everything you see in the image in detail, including all objects and background elements.}''
\end{itemize}

\paragraph{Generalization to Open-Ended Visual Question Answering.}
To examine whether HART transfers beyond image captioning, we further evaluate LLaVA-1.5-7B on MSCOCO under three open-ended visual question answering (VQA) prompts targeting action interaction (\texttt{VQA-1}: ``\textit{What is happening in this image, and what objects are being used or interacted with?}''), spatial layout (\texttt{VQA-2}: ``\textit{Where are the main objects located relative to each other in this scene?}''), and scene reasoning (\texttt{VQA-3}: ``\textit{What kind of place or situation is shown in this image, and which visible objects support your answer?}'').

\begin{table}[ht]
    \centering
    \caption{
    Object hallucination detection performance (AUROC, \%) on open-ended VQA tasks on MSCOCO using LLaVA-1.5-7B. Average generated token lengths are shown in parentheses.
    }
    \label{tab:vqa_open_ended}
    \resizebox{\columnwidth}{!}{%
    \begin{tabular}{lcccc}
        \toprule
        \textbf{Method} & \textbf{VQA-1} {\scriptsize(96.3)} & \textbf{VQA-2} {\scriptsize(59.2)} & \textbf{VQA-3} {\scriptsize(108.1)} & \textbf{Average} \\
        \midrule
        Category NLL~\cite{zhou2024analyzing} & 58.90 & 62.52 & 63.30 & 61.57 \\
        Entropy~\cite{malinin2021uncertainty} & 73.87 & 73.92 & 63.93 & 70.57 \\
        IC~\cite{jiang2024interpreting} & 73.81 & 63.53 & 73.08 & 70.14 \\
        GLSim~\cite{park2025glsim} & 68.03 & 59.00 & 71.33 & 66.12 \\
        SVAR~\cite{jiang2025devils} & 78.15 & 67.37 & 77.93 & 74.48 \\
        PAS~\cite{hoang2026pas} & 80.87 & 80.13 & 82.13 & 81.04 \\
        \midrule
        \textbf{Ours} & \textbf{83.72} & \textbf{83.84} & \textbf{83.30} & \textbf{83.62} \\
        \bottomrule
    \end{tabular}%
    }
\end{table}

As shown in Table~\ref{tab:vqa_open_ended}, HART achieves the best AUROC across all three VQA tasks, reaching an average of 83.62\% and outperforming PAS by 2.58 points. HART stays consistent across all three question types (83.30\% to 83.84\%), whereas baselines such as SVAR, IC, GLSim, and Entropy vary by about 10 points across tasks. These results show that the uncertainty accumulated over preceding steps remains a useful signal in open-ended VQA tasks.

\begin{table*}[t]
    \centering
    \caption{
    Object hallucination detection performance (AUROC, \%) on recent Qwen3.5 and Qwen3.8 vision-language models across MSCOCO and Pascal VOC. The average is computed over all model and dataset combinations.
    }
    \label{tab:recent_qwen}
    \small
    \begin{tabular}{lcc|cc|cc|c}
        \toprule
        \textbf{Method}
        & \multicolumn{2}{c|}{\textbf{Qwen3.5-0.8B}}
        & \multicolumn{2}{c|}{\textbf{Qwen3.5-4B}}
        & \multicolumn{2}{c|}{\textbf{Qwen3.8-27B}}
        & \textbf{Average} \\
        \cmidrule(lr){2-3}
        \cmidrule(lr){4-5}
        \cmidrule(lr){6-7}
        & \textbf{MSCOCO} & \textbf{Pascal VOC}
        & \textbf{MSCOCO} & \textbf{Pascal VOC}
        & \textbf{MSCOCO} & \textbf{Pascal VOC}
        & \\
        \midrule
        Category NLL~\cite{zhou2024analyzing}
        & 55.00 & 67.25
        & 60.42 & 68.05
        & 58.34 & 69.68
        & 63.12 \\
        Entropy~\cite{malinin2021uncertainty}
        & 59.14 & 50.91
        & 58.05 & 51.53
        & 47.54 & 44.06
        & 51.87 \\
        IC~\cite{jiang2024interpreting}
        & 63.71 & 72.37
        & 68.58 & 74.68
        & 67.39 & 73.36
        & 70.02 \\
        GLSim~\cite{park2025glsim}
        & 71.99 & 70.25
        & 66.89 & 60.33
        & 75.01 & 76.38
        & 70.14 \\
        SVAR~\cite{jiang2025devils}
        & 61.19 & 62.89
        & 60.51 & 62.29
        & 57.30 & 53.38
        & 59.59 \\
        PAS~\cite{hoang2026pas}
        & 67.42 & 64.10
        & 72.67 & 72.17
        & 76.27 & 79.17
        & 71.97 \\
        \midrule
        \textbf{Ours}
        & \textbf{75.85} & \textbf{76.20}
        & \textbf{75.63} & \textbf{75.79}
        & \textbf{76.77} & \textbf{80.07}
        & \textbf{76.72} \\
        \bottomrule
    \end{tabular}
\end{table*}

\subsection{Evaluation on More Recent Vision-Language Models}
\label{app:recent_qwen}

To evaluate HART on more recent vision-language models, we conduct additional experiments on Qwen3.5-0.8B, Qwen3.5-4B, and Qwen3.8-27B using MSCOCO and Pascal VOC. HART only needs output token probabilities, so it can be applied to these models without any modification. These models produce very long responses under the default prompt, so the Short prompt is used for all three models. The thinking mode is disabled during generation.

Table~\ref{tab:recent_qwen} reports the object hallucination detection results in AUROC. HART achieves the highest AUROC on both datasets across all three model sizes. On average, HART reaches 76.72\% AUROC and outperforms the strongest baseline PAS by 4.75 points. The gains are largest on the lightweight Qwen3.5-0.8B model, where HART surpasses PAS by 8.43 points on MSCOCO and 12.10 points on Pascal VOC. These results show that HART remains effective on recent vision-language models.

\subsection{Qualitative Analysis}
\label{app:visualization}

We provide qualitative examples to illustrate the complementary roles of current risk and preceding generation uncertainty in HART.

\begin{figure*}[t]
    \centering
    \includegraphics[width=0.90\textwidth]{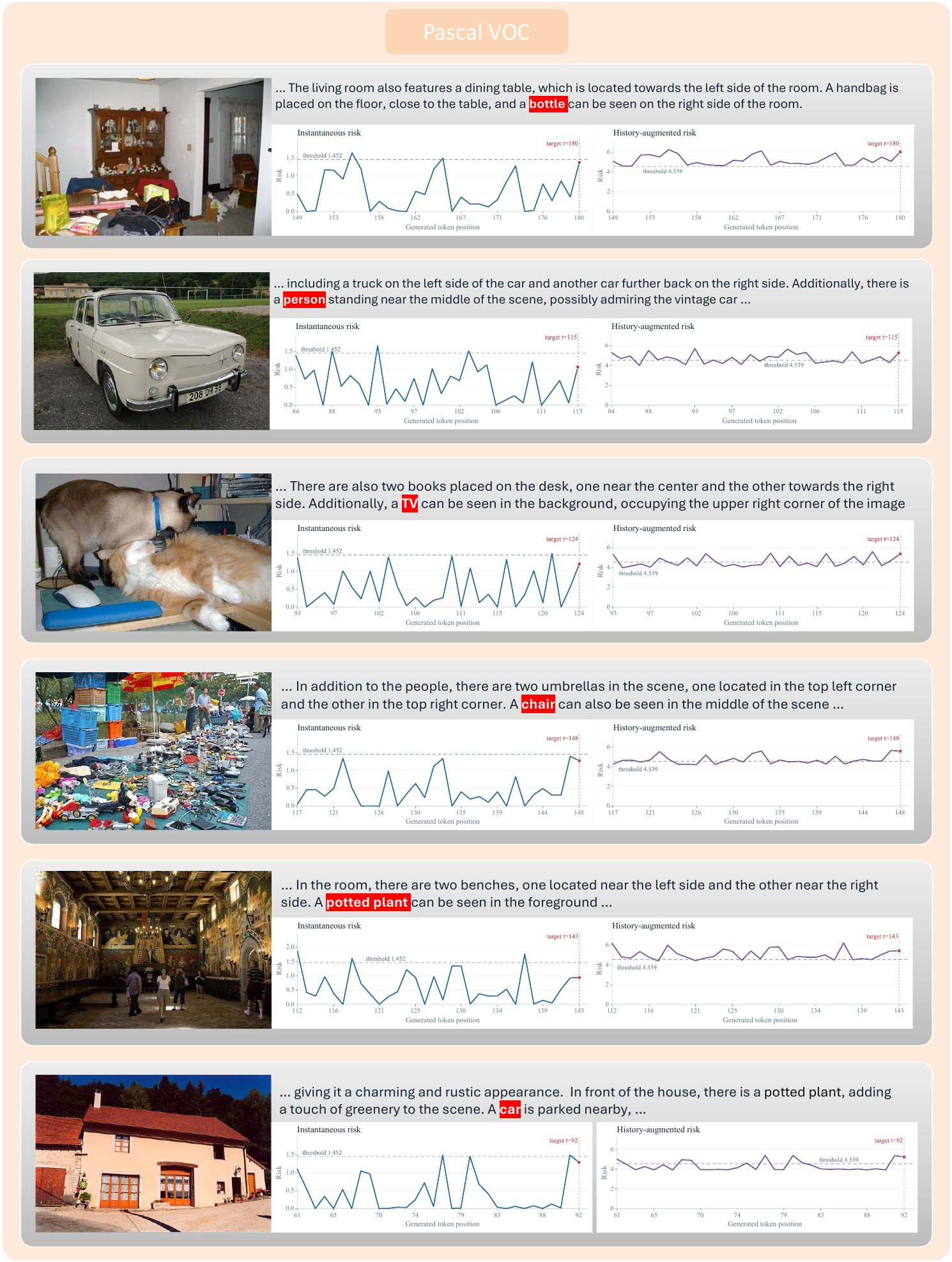}
    \caption{
    Qualitative examples on Pascal VOC where hallucinated objects have relatively low current risk but elevated uncertainty in the preceding decoding trajectory. The red word marks the target hallucinated object. Although the current prediction appears relatively confident, incorporating the preceding generation uncertainty produces a higher HART score at the target object.
    }
    \label{fig:voc_visualization}
\end{figure*}

\paragraph{Hallucinations with low current risk.}
Figure~\ref{fig:voc_visualization} shows examples from Pascal VOC where the target hallucinated object has relatively low current risk. Based on the current prediction alone, these objects are therefore difficult to distinguish from grounded predictions. However, the preceding decoding trajectory contains elevated uncertainty, which increases the HART score at the target object. These examples show that uncertainty associated with a hallucinated object can emerge before the object itself is generated and may not be fully reflected in its current risk.

\begin{figure*}[t]
    \centering
    \includegraphics[width=0.90\textwidth]{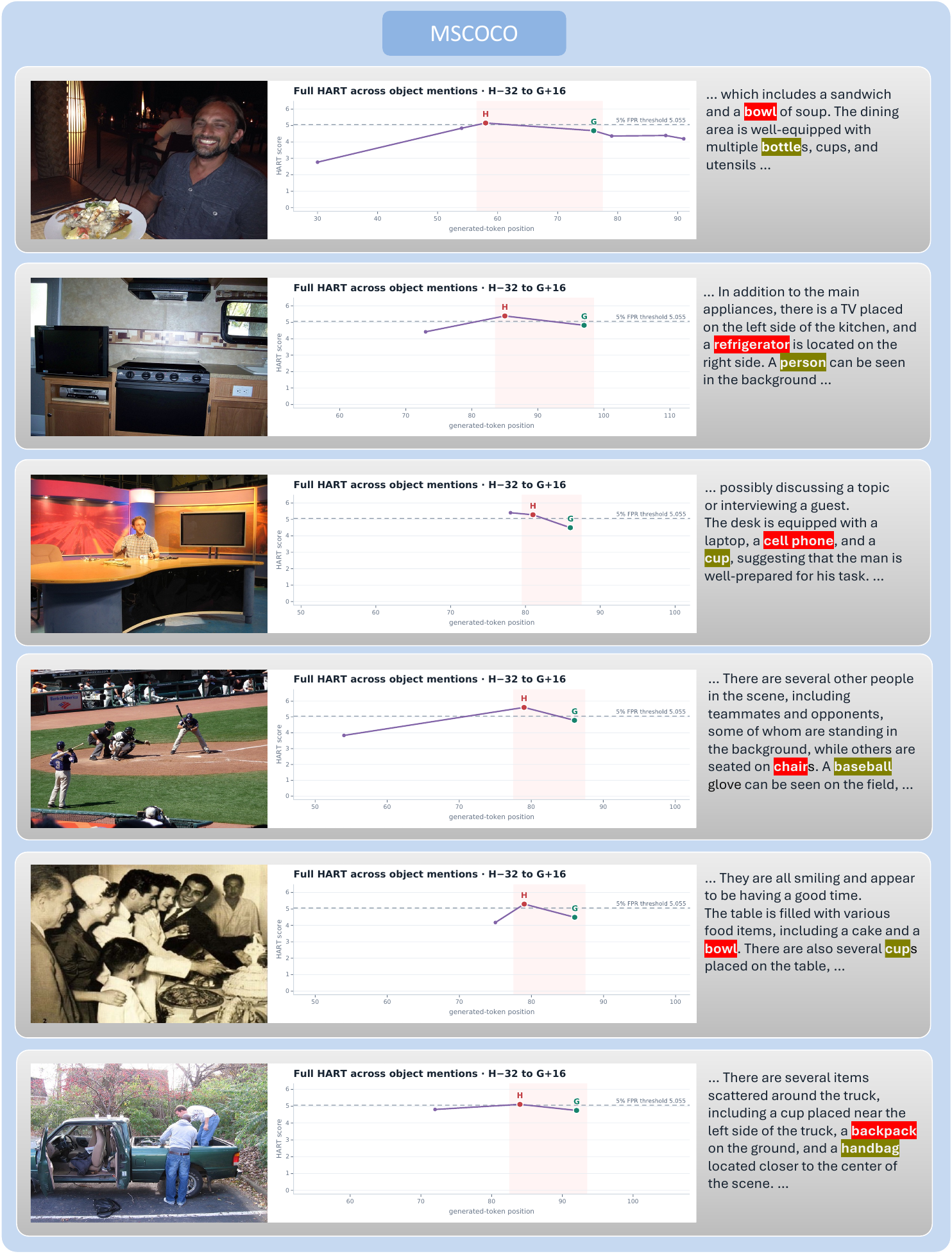}
    \caption{
    Qualitative examples on MSCOCO showing grounded objects generated shortly after hallucinated ones. \textcolor{red}{H} denotes a hallucinated object and \textcolor{green!50!black}{G} denotes the subsequent grounded object.
    Preceding generation uncertainty remains elevated after the hallucination, while the lower current risk of the grounded object reduces its full HART score.
    }
    \label{fig:coco_visualization}
\end{figure*}

\paragraph{Grounded objects following hallucinations.}
Figure~\ref{fig:coco_visualization} shows examples from MSCOCO where a hallucinated object is followed shortly by a grounded object. Because the uncertainty accumulated over preceding decoding steps changes gradually, its contribution can remain high for the subsequent object. The current risk provides complementary information in these cases. When the later object is generated with lower current risk, the full HART score decreases relative to the preceding hallucinated object. This helps distinguish grounded objects even when the preceding decoding trajectory contains elevated uncertainty.

\end{document}